\documentclass[10pt,twocolumn,letterpaper]{article}
\usepackage[pagenumbers]{cvpr}
\usepackage[T1]{fontenc}
\usepackage{xspace}
\usepackage{placeins}
\usepackage{multicol}
\usepackage{float}
\ExplSyntaxOn
\clist_const:Nn \c_craft_float_commands_clist
  { @dbflt, @dblfloatplacement, @addtodblcol, @addtocurcol,
    @addtotoporbot, @addtobot, @doclearpage, @combinedblfloats }
\clist_map_inline:Nn \c_craft_float_commands_clist
  { \cs_gset_eq:cc { craft_main_#1 } { #1 } }
\ExplSyntaxOff
\usepackage{stfloats}
\ExplSyntaxOn
\clist_map_inline:Nn \c_craft_float_commands_clist
  {
    \cs_gset_eq:cc { craft_supp_#1 } { #1 }
    \cs_gset_eq:cc { #1 } { craft_main_#1 }
  }
\NewDocumentCommand \CraftSupplementFloats { }
  {
    \clist_map_inline:Nn \c_craft_float_commands_clist
      { \cs_set_eq:cc { ##1 } { craft_supp_##1 } }
  }
\ExplSyntaxOff
\floatstyle{ruled}
\newfloat{algorithm}{tbp}{loa}
\floatname{algorithm}{Algorithm}
\floatstyle{plain}
\usepackage[globalcitecopy]{bibunits}
\makeatletter
\renewcommand{\@bibunitname}{\jobname-bu\the\@bibunitauxcnt}
\makeatother
\usepackage{tikz}
\usetikzlibrary{arrows.meta,calc}

\AtBeginDocument{%
  \crefname{figure}{Fig.}{Figs.}%
  \Crefname{figure}{Fig.}{Figs.}%
  \crefname{table}{Tab.}{Tabs.}%
  \Crefname{table}{Tab.}{Tabs.}%
}
\newcommand{\method}{DuetCrafter\xspace}

\definecolor{cvprblue}{rgb}{0.21,0.49,0.74}
\usepackage[pagebackref,breaklinks,colorlinks,allcolors=cvprblue,hypertexnames=false]{hyperref}
\def\confName{CVPR}
\def\confYear{2027}

\title{DuetCrafter: Agentic Hybrid 3D Modeling with Geometric Tools 
\\
for High-Fidelity Mesh Generation}
\author{%
Jiarui Liu\textsuperscript{1,2}\quad
Weiyu Li\textsuperscript{1,2}\quad
Xiao Chen\textsuperscript{2}\quad
Zihao Wang\textsuperscript{2}\quad
Jiazheng Liu\textsuperscript{3}\quad
Ping Tan\textsuperscript{1,\textdagger}
\\[0.5em]
{\normalsize \textsuperscript{1}The Hong Kong University of Science and Technology}
\\
{\normalsize \textsuperscript{2}LightIllusion\qquad \textsuperscript{3}Beihang University}
\\[0.5em]
{\normalsize \textsuperscript{\textdagger}Corresponding author.}
}
\hypersetup{%
  pdftitle={DuetCrafter: Agentic Hybrid 3D Modeling with Geometric Tools for High-Fidelity Mesh Generation},
  pdfauthor={Jiarui Liu, Weiyu Li, Xiao Chen, Zihao Wang, Jiazheng Liu, Ping Tan}
}

\makeatletter
\g@addto@macro\@maketitle{\par\noindent
\begin{minipage}{\textwidth}
  \centering
  \captionsetup{hypcap=false}
  \includegraphics[width=\linewidth]{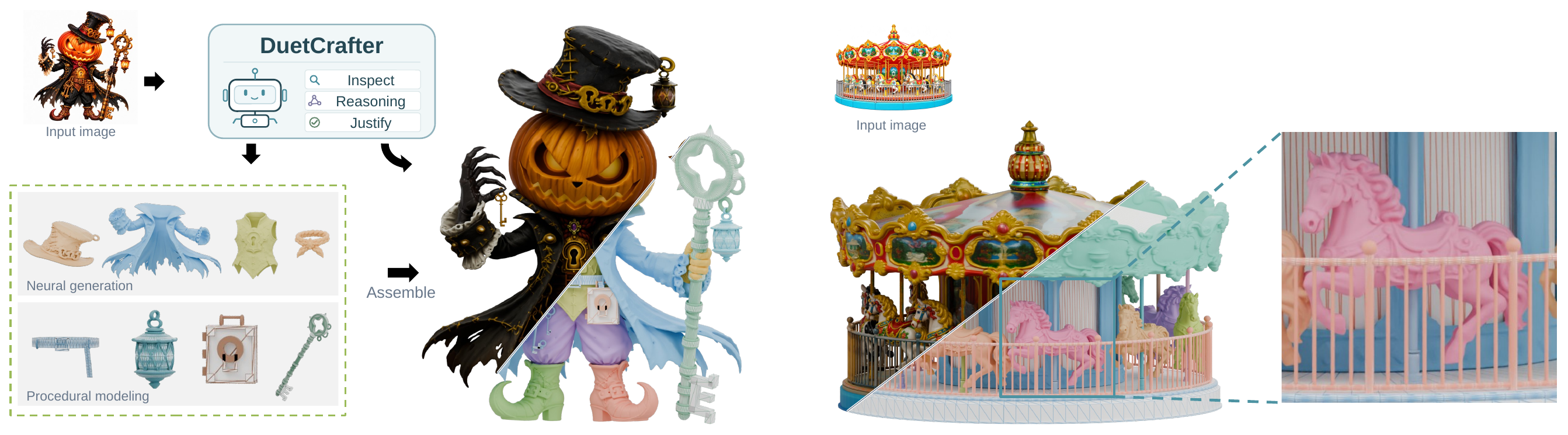}
  \captionof{figure}{
Overview of \method.
\textbf{Left:} Given a single reference image, an LLM agent coordinates visual planning, part generation, and geometric refinement to assemble detailed components into a coherent, well-fitted 3D object.
\textbf{Right:} Examples highlight the fine geometric detail of the generated models.
Solid-shaded parts are produced by native 3D generation, while wireframe parts are constructed procedurally.
The agent selects the modeling strategy for each part.}
  \label{fig:teaser}
\end{minipage}
\par
}
\makeatother

\begin{document}
\maketitle
\begin{abstract}
Agentic coding has made 3D modeling increasingly interactive, yet existing modeling agents rely primarily on procedural scripts and struggle to represent intricate free-form geometry.
We present \method, a hybrid agentic 3D modeling framework that integrates native 3D generation as a first-class primitive alongside procedural modeling, linking high-level visual reasoning with geometry-aware manipulation through three components.
First, a whole-to-part visual planner uses whole-object multi-view images as shared context to guide multi-view part completion.
The resulting part images condition native 3D generation, promoting spatial and geometric consistency across independently generated 3D components.
Second, agent-accessible geometric tools operate directly on generated meshes: contact-region alignment estimates rigid placement from rendered surface correspondences, while as-rigid-as-possible (ARAP) deformation resolves residual interpenetrations and surface mismatches.
Third, an agentic orchestrator coordinates hybrid part selection, typed assembly relations, and rendered feedback, supported by dependency-aware execution and a four-step distilled native generator to curb per-part inference cost.
Across a diverse benchmark, \method outperforms both 3D-code agents and recent part-level generation models in geometric quality, aesthetics, and alignment with the input image.
Project page: \url{https://liuliujerry.github.io/DuetCrafter-project/}.
\end{abstract}

\section{Introduction}
\label{sec:intro}

A practical 3D modeling workflow should produce detailed geometry, preserve meaningful part structures, and allow iterative editing of individual components.

Recent work has explored complementary paradigms toward this goal.
Large language models (LLMs) can perform 3D modeling and detailed revisions through natural language instructions, executable modeling programs, and visual feedback~\cite{huang2024blenderalchemy,du2024blenderllm}. However, constructing detailed free-form geometries remains challenging, as complex shapes are difficult to express through a manageable sequence of modeling operations.
In contrast, native 3D generators learn geometric priors directly from 3D assets and can synthesize complex meshes from images~\cite{xiang2025native}. However, existing approaches typically rely on fixed-dimensional latent representations and generate geometry through largely monolithic processes. Such pipelines are often decoupled from the agent's iterative control, limiting their suitability for fine-grained, part-aware modeling. Moreover, representing increasingly complex geometries within a fixed-dimensional latent space can constrain geometric fidelity, potentially degrading the quality of intricate details. 
Recent part-level generation methods introduce meaningful semantic control and explicitly represent inter-part relationships. Nevertheless, they still lack the flexibility to independently revise individual parts after assembly.
FlexPart~\cite{flexpart} supports part generation through point, box, and mask prompts, but still lacks local geometric revision. FullPart~\cite{ding2026fullpart} improves part-level detail through dedicated full-resolution grids, yet its demonstrated editing interface primarily operates on 3D bounding-box layouts rather than local surface constraints; Furthermore, those methods rely on part-annotated 3D training data, potentially limiting generalization to unfamiliar part geometries and compositions. Despite this progress, none of the compared methods fully satisfies all these requirements, as summarized in Tab.~\ref{tab:modeling_capabilities}.

\begin{table}[t]
  \centering
  \caption{Modeling capabilities by formulation. Graphical icons distinguish supported, limited support, and unsupported.}
  \label{tab:modeling_capabilities}
  \includegraphics[width=\columnwidth]{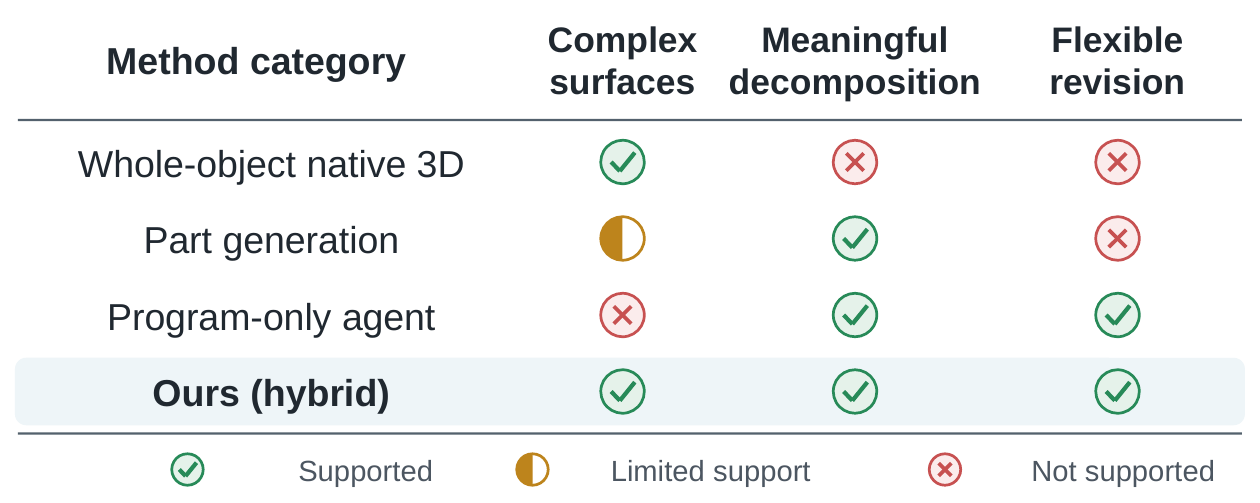}
\end{table}

These limitations motivate a hybrid modeling paradigm that combines the complementary strengths of procedural modeling and native 3D generation. In this paradigm, native 3D generation serves as a low-level modeling primitive within the agent's action space, enabling the agent to adaptively select a construction strategy for each part, assemble the resulting components, and iteratively refine their geometry.
However, realizing such a workflow introduces a fundamental challenge: components within an object are often tightly coupled through spatial and geometric relationships. Generating parts independently can lead to inconsistent proportions, misaligned boundaries, and mismatched contact regions, compromising the coherence of the assembled object. Addressing this challenge requires a bidirectional interface between the high-level agent and the low-level generative model. The agent must be able to convey its design intent and structural constraints to guide geometry generation, while the resulting geometry must be exposed in a structured and editable form, allowing the agent to inspect, evaluate, and revise individual components.

We introduce \method, a framework for complex 3D object modeling that consists of three key components: cascaded multi-view visual planning, agent-accessible geometric processing tools, and an agentic system that coordinates their execution.
First, we develop a coarse-to-fine visual planning strategy that establishes a shared global understanding of the object and uses it to guide local part generation. An image generation model first produces multiple views of the complete object. A subsequent part-level image generation model synthesizes local views conditioned on the global views and semantically grounded part descriptions. Hierarchical generation process propagates both part shape imagination and  global spatial context into the visual targets for individual parts, thereby providing spatially consistent guidance for subsequent 3D generation.
Second, we provide agent-accessible geometric processing tools that enable the agent to directly manipulate generated meshes through compact visual annotations. Specifically, contact annotations placed on renderings of the actual meshes guide rigid placement and alignment, while residual geometric intersections can trigger as-rigid-as-possible (ARAP) deformation~\cite{sorkine2007arap} to adapt deformable components to their assembled surroundings. These operations translate high-level semantic decisions about component connections and surface compatibility into concrete geometric transformations.
Third, we develop an agentic modeling system that integrates visual planning and geometric processing into a unified workflow. We introduce typed geometric relations that distinguish interface joining, extended surface fitting, and localized attachment. These relations provide structured objectives for selecting appropriate geometric operations and determining assembly constraints. Furthermore, we investigate model distillation for local native 3D inference, evaluating its quality--latency trade-off in conjunction with downstream assembly performance.

We summarize our contributions as follows:
\begin{itemize}
\item Visual planning for consistent part generation. We introduce a hierarchical generation strategy that combines whole-object multi-view generation with context-conditioned part-level views, providing spatially consistent visual targets for geometrically coupled components.

\item Agent-accessible geometric processing. We develop geometry-aware tools that translate contact-region specifications and sparse deformation constraints into rigid alignment and ARAP-based surface adaptation, enabling direct geometric manipulation of generated meshes.

\item Hybrid agentic 3D modeling. We develop an agentic system that coordinates procedural modeling and native 3D generation through adaptive representation selection, typed assembly relations, and dependency-aware execution. We further investigate local model distillation to improve inference efficiency while preserving downstream modeling quality.

\end{itemize}
\section{Related Work}
\label{sec:related_work}

\subsection{Agentic 3D Modeling}
\label{sec:related_agentic}

Language and vision-language agents connect perception and reasoning with executable actions, supporting robotic manipulation, motion planning, and policy synthesis~\cite{liang2022codeaspolicies,huang2023voxposer,shi2026maestro,elmaaroufi2026rho}.
In graphics, agent-based approaches translate semantic instructions into executable modeling programs.
Early work attempts to write Blender code using language models~\cite{huang2024blenderalchemy,du2024blenderllm,gu2025blendergym}. with BlenderLLM~\cite{du2024blenderllm} fine-tuning LLMs via self-improvement and BlenderGym~\cite{gu2025blendergym} studying compute allocation between generation and verification.
Subsequent systems broaden the representation to CAD programs~\cite{fan2025caddesigner,barkley2026cadsmith,shui2026articad}, URDF-based articulated assemblies~\cite{zhou2026articraft}, structured modeling DSLs with assembly constraints~\cite{lin2026procedura,wang2026adsl}, and Three.js reconstructions verified by rendering~\cite{img2threejs2026}.
Articraft~\cite{zhou2026articraft} exposes a part-and-joint SDK, while Procedura~\cite{lin2026procedura} and aDSL~\cite{wang2026adsl} support assembly constraints and iterative refinement through structured modeling interfaces.
Img2threejs~\cite{img2threejs2026} translates reference images into procedural Three.js programs, using rendered feedback to assess reconstruction quality.

At the scene level, LLMs generate structured spatial layouts with variable numbers of components~\cite{feng2023layoutgpt,yang2024holodeck,hu2024scenecraft}.
SceneSmith~\cite{pfaff2026scenesmith} coordinates agents for asset generation and retrieval, placement, and physical validation to automate indoor scene construction.
Scenethesis~\cite{ling2025scenethesis} combines language-based planning with visual layout refinement and physics-aware pose optimization.
LiteReality-Agent~\cite{huang2026literealityagent} reconstructs interactable indoor scenes from RGB-D scans through iterative editing of executable scene programs.

These works demonstrate agents' ability to reason about spatial relationships.
Building on this capability, we focus on high-fidelity modeling of complex objects.
Such objects often contain detailed free-form parts that are difficult to express through compact, primitive-based modeling programs.
This motivates combining native 3D synthesis with agent-driven part decomposition, planning, contact alignment, and geometric refinement.

\subsection{Native and Part-Based 3D Generation}
\label{sec:related_native}

Native 3D generators learn geometric priors directly from 3D data, enabling detailed surface synthesis that is difficult to express through compact procedural programs.
Common representations include latent vector sets~\cite{zhang2023shape2vecset,zhang2024clay,hunyuan2025hunyuan21,li2025triposg} and spatially structured latents~\cite{xiang2025trellis,xiang2025native}.
Recent works further improve surface fidelity through two-stage geometric refinement~\cite{li2025craftsman3d}, spatial sparse attention~\cite{wu2025direct3ds2}, normal-map bridging~\cite{ye2025hi3dgen}, or data-dependent latent flows~\cite{deng2026detailgen3d}.
Although these models synthesize intricate shapes in a single pass, their monolithic outputs are hard to decompose or edit locally.

Part-based methods introduce explicit component structure.
PartGen~\cite{chen2025partgen} uses multi-view diffusion for part segmentation and context-aware completion, PartCrafter~\cite{lin2025partcrafter} jointly generates interacting part meshes, and FullPart~\cite{ding2026fullpart} allocates a full-resolution grid to each part while supporting localized regeneration through layout edits.
FlexPart~\cite{flexpart} further provides point-, box-, and mask-conditioned part generation, offering flexible control over individual components.
Such layout- and prompt-level control does not directly specify how realized contact surfaces should be aligned or adapted to satisfy assembly constraints.

Hybrid systems further connect agent reasoning with native 3D synthesis.
aDSL~\cite{wang2026adsl} conditions generation on procedural scaffolds, while PartBloom~\cite{partbloom2026} refines agent-built voxel proxies with TRELLIS and decodes parts from a shared structured latent.
Both rely on agent-constructed 3D proxies to convey geometric intent.
For intricate free-form parts, however, accurately constructing these proxies can itself be challenging, and inaccuracies in the initial approximation may introduce misleading constraints into subsequent synthesis.
Our method instead uses multi-view images as the interface between agent reasoning and native 3D generation.
These images convey detailed shape cues and inter-part context in a form directly accessible to VLMs and image-conditioned 3D generators, without requiring agent-authored geometric proxies.
The resulting meshes are then aligned and refined using agent-accessible geometric tools.

\subsection{Geometric Registration and Editing}
\label{sec:related_geometry}
Classical geometry processing provides established methods for shape correspondence, registration, and deformation.
Iterative closest point~\cite{besl1992registration} aligns shapes by alternating correspondence estimation and rigid transformation updates.
Heat Kernel Signatures~\cite{sun2009hks} provide intrinsic multiscale descriptors for shape matching, while functional maps~\cite{ovsjanikov2012functional} encode correspondences as linear operators between function spaces.

Laplacian surface editing~\cite{sorkine2004laplacian} and Poisson-based editing~\cite{yu2004poisson} propagate local edits through differential representations while preserving geometric detail.
ARAP~\cite{sorkine2007arap} penalizes deviations from local rigidity, while embedded deformation~\cite{sumner2007embedded} propagates edits through a deformation graph.
Green Coordinates~\cite{lipman2008green} support cage-based deformation, and bounded biharmonic weights~\cite{jacobson2011bbw} provide smooth, shape-aware influence weights for points, bones, and cages.

Applying these tools to assembly requires translating semantic intent into geometric correspondences and constraints.
Our agent identifies intended contact regions, specifies deformation controls and targets, and inspects rendered results, connecting semantic assembly reasoning with numerical geometry processing.
\begin{figure*}[t]
  \centering
  \includegraphics[width=\textwidth]{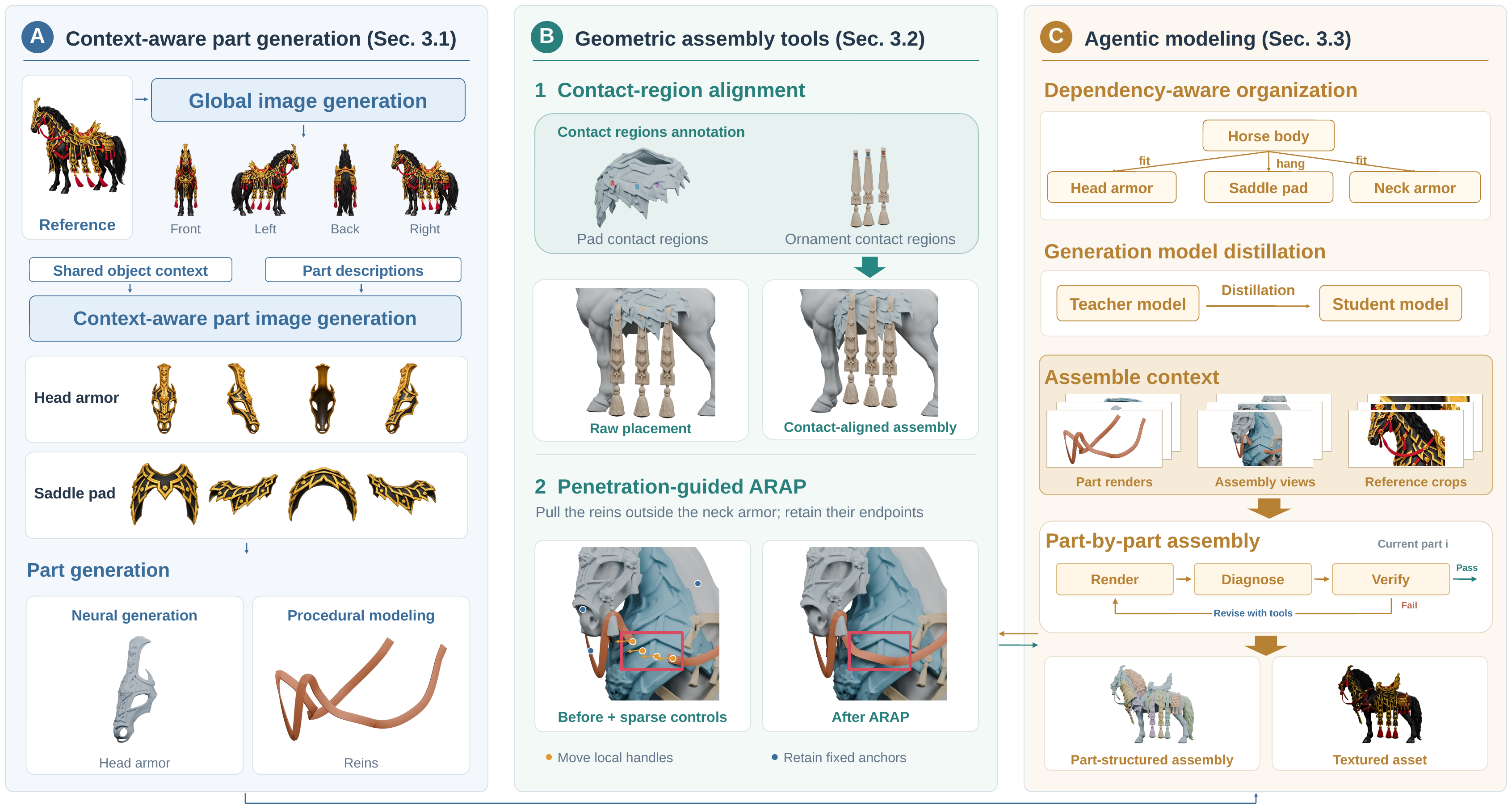}
  \caption{Overview of \method, illustrated with a horse model.
(A) Context-aware planning guides hybrid part generation through neural generation and procedural modeling.
(B) Geometry-aware editing tools enable the agent to refine assemblies through rigid contact-region alignment and ARAP-based surface deformation.
(C) The agentic modeling system coordinates hybrid part construction, relation-aware assembly, and feedback-driven refinement.}
  \label{fig:pipeline}
\end{figure*}

\section{Method}
\label{sec:method}

Given a reference image of a complex object, \method constructs a part-structured 3D asset whose components are faithful to the input and geometrically consistent with one another (Fig.~\ref{fig:pipeline}).
We first synthesize spatially aligned 3D parts via whole-to-part multi-view visual planning (Sec.~\ref{sec:multiview_planner}).
We then equip the agent with two geometric tools operating directly on the generated meshes: contact-region alignment for rigid placement and penetration-guided ARAP deformation for local surface adaptation (Sec.~\ref{sec:assembly_tools}).
Finally, an agentic modeling system coordinates hybrid part construction, typed assembly relations, and local inference acceleration (Sec.~\ref{sec:harness}).

\subsection{Context-Aware 3D Part Generation}
\label{sec:multiview_planner}
To capture intricate details of freeform surfaces while preserving the precision required for regular shapes, we adopt a hybrid representation. We use native 3D generative models to synthesize parts with complex surfaces. These parts must conform to the object's overall structure and remain geometrically consistent with one another. Procedural modeling exposes the construction process through readable code or configuration files, whereas the internal process of native 3D generation remains opaque to the agent. Generating each part in a separate call can yield individually plausible components with incompatible proportions or inconsistent cross-part geometry, even when each call is conditioned on a cropped view of the target part.
Conditioning on agent-authored procedural proxies offers an alternative way. However, primitive-based proxies struggle to approximate ornate shapes accurately, and the resulting approximation errors can propagate into subsequent surface synthesis.

We instead establish a shared spatial interface through hierarchical multi-view image generation.
Given a reference image $I_{\mathrm{ref}}$, we first synthesize whole-object views $\mathcal{W}$ across a set of viewpoints $\mathcal{V}$ to form a consistent visual plan of the complete object.
A vision-language model (VLM) then parses and grounds individual components within $\mathcal{W}$, linking each semantic part to its visible appearance, relative scale, and neighboring attachments in the shared layout.
For each grounded component $i$, we generate part-centric views aligned to the same viewpoints $\mathcal{V}$:
\begin{equation}
  \mathcal{P}_i
  = G_{\mathrm{part}}\!\left(
      I_{\mathrm{ref}}, \mathcal{W}, s_i; \mathcal{V}
    \right),
  \label{eq:part_multiview_plan}
\end{equation}
where $\mathcal{P}_i=\{P_{i,v}\}_{v\in\mathcal{V}}$ denotes the synthesized part views, $s_i\in S$ is the agent's semantic description of component $i$.

\begin{figure}[t]
  \centering
  \includegraphics[width=\columnwidth]{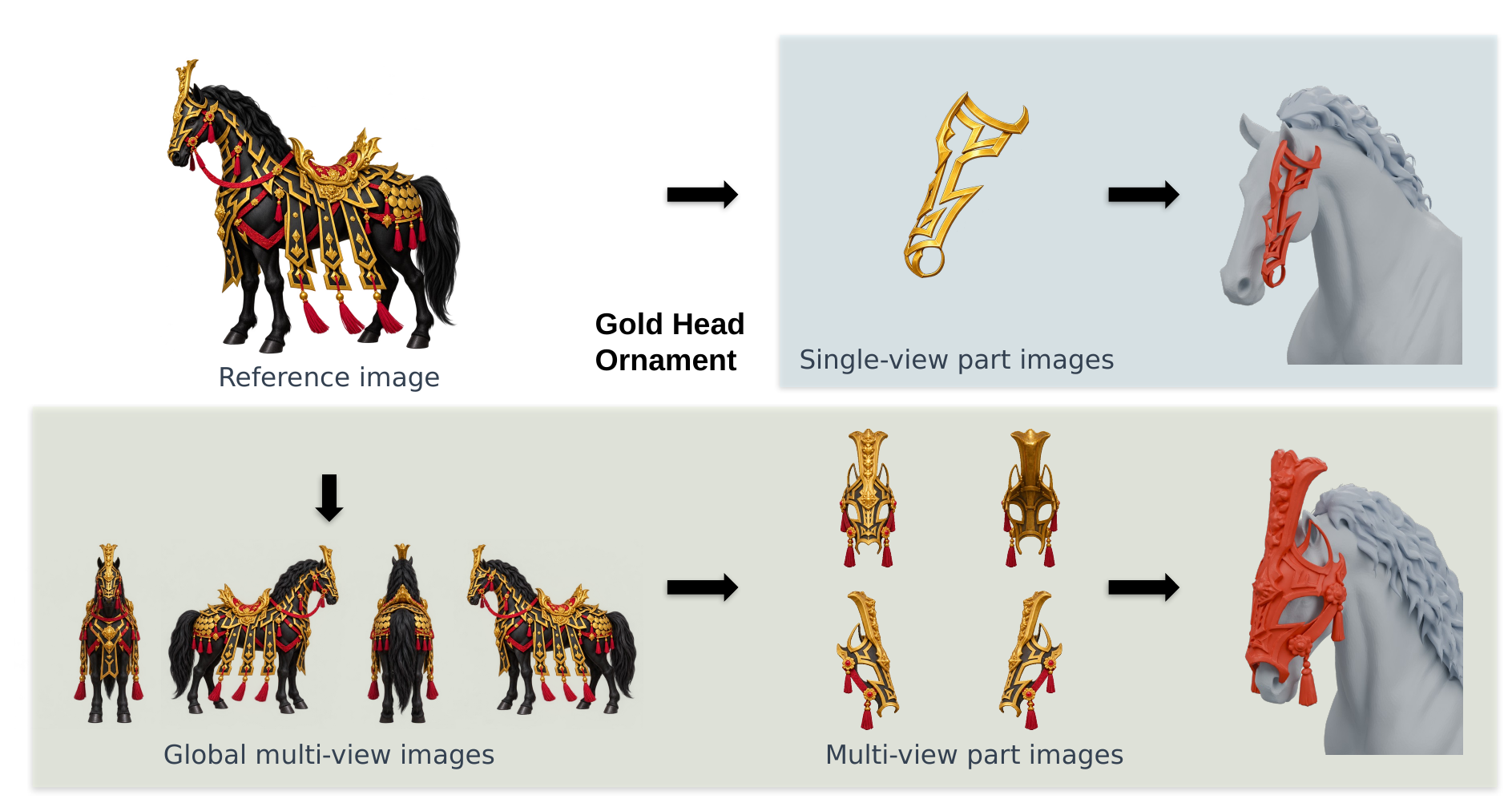}
  \caption{Qualitative example of head-armor geometry.
  The single-view face plate is one-sided, whereas the multi-view head tack extends across the forehead and both sides of the head.
}
  \label{fig:horse_multiview_ablation}
\end{figure}

We pass each view set $\mathcal{P}_i$ to a multi-view-conditioned native 3D generator built on the 3DShape2VecSet representation~\cite{zhang2023shape2vecset,li2025craftsman3d} to produce a component mesh, which is then assembled and refined using the tools in Sec.~\ref{sec:assembly_tools}.
Fig.~\ref{fig:horse_multiview_ablation} highlights the effect of multi-view conditioning: while a single part image yields a shallow, one-sided faceplate on the horse's head armor, conditioning on the multi-view plan $\mathcal{P}_i$ produces geometry that can be fitted onto the forehead and cheeks of the horse, demonstrating that the context-aware part generation design effectively enhances the geometric consistency across components.

\subsection{Tools for Agentic 3D Part Assembly}
\label{sec:assembly_tools}

Even with shared multi-view guidance, stochastic image and 3D synthesis can yield component meshes with slightly mismatched proportions or interfaces.
Reliable assembly therefore cannot rely solely on visual pose estimation and must inspect and operate on the actual mesh geometry.
We provide two geometric tools that translate the agent's visual diagnoses on rendered meshes into numerical operations: contact-region alignment for rigid placement and penetration-guided ARAP deformation for local surface adaptation.

\paragraph{Contact-region alignment.}
Predicting 3D part poses directly with a VLM inevitably introduces placement errors, and exact alignment with image-inferred poses can conflict with physical contact between adjacent components.
In these cases, preserving intended inter-part contacts takes precedence over matching absolute view-projected poses.
Because our components are arbitrary free-form meshes without predefined joints, identifying which regions should meet is nontrivial.
We resolve this by leveraging VLM reasoning directly on rendered geometry: given a pair of candidate meshes, we render both parts, maintain pixel-to-face correspondences, and feed the renders alongside the global views to the VLM to annotate the mating regions.
Backprojecting these pixel annotations onto the meshes yields vertex-level contact sets $\mathcal{C}_i$ and $\mathcal{C}_j$, from which we compute the relative rigid transformation:
\begin{equation}
  T^{\star}=\underset{T\in\mathrm{SE}(3)}{\arg\min}\;
  E_{\mathrm{contact}}\!\left(T\mathcal{C}_i,\mathcal{C}_j\right),
  \label{eq:slot_alignment}
\end{equation}
where $E_{\mathrm{contact}}$ measures the discrepancy between the two interface regions and is minimized via least-squares alignment.
Grounding placement directly on generated surface vertices gives the agent a concrete geometric target, as illustrated in Fig.~\ref{fig:pipeline}(B, top), where three hanging ornaments are snapped onto their annotated contact patches on the saddle pad.

\paragraph{Penetration-guided ARAP deformation.}
When two surfaces have incompatible curvature or slight proportional mismatches, rigid placement alone cannot eliminate interpenetration.
We therefore enable agent-driven surface adaptation by converting 2D visual annotations into 3D deformation constraints.
Specifically, we render the assembled region showing the interpenetration, and the agent marks control handles together with intended displacement directions and fixed anchors in image space.
We project the selected pixels onto the deformable mesh surface and triangulate 3D displacement targets via multi-view epipolar constraints, turning visual diagnoses---such as a flexible strap clipping into underlying armor---into sparse geometric boundary conditions.

We then deform the entire component via as-rigid-as-possible (ARAP) surface deformation~\cite{sorkine2007arap}.
Let $\mathbf{p}_a$ and $\mathbf{x}_a$ denote the original and deformed vertex positions of the component in its assembly pose.
ARAP minimizes the local rigidity energy
\begin{equation}
  \begin{aligned}
    E_{\mathrm{ARAP}} = \sum_a\sum_{b\in\mathcal{N}(a)} w_{ab}
    \big\| (\mathbf{x}_a-\mathbf{x}_b)
    - R_a(\mathbf{p}_a-\mathbf{p}_b)\big\|_2^2,
  \end{aligned}
  \label{eq:arap_energy}
\end{equation}
over edited positions and local rotations $R_a\in\mathrm{SO}(3)$ subject to the control-point targets and fixed anchors, where $\mathcal{N}(a)$ is the vertex neighborhood and $w_{ab}$ are the edge weights.
Here ARAP acts as a geometric regularizer around the agent's sparse edit, coupling high-level semantic judgment with smooth, detail-preserving optimization.
As shown in Fig.~\ref{fig:pipeline}(B, bottom), when the reins intersect the horse's neck armor, the agent places control points near the penetration while anchoring the endpoints, pulling the reins outside the armor while leaving the rest intact.

\subsection{Agentic Modeling System}
\label{sec:harness}

Our agentic orchestrator unifies visual planning, hybrid part generation, and geometric tools into an iterative modeling loop.
It selects an appropriate representation per component, encodes structural dependencies, and guides tool selection and verification from rendered feedback.

\paragraph{Part structure definition.}
We represent each object as a typed assembly graph $\mathcal{T}=(\mathcal{U},\mathcal{E})$, comprising a rooted assembly tree and additional neighbor edges that encode contact relationships.
Each node in $\mathcal{U}$ stores a component's semantic description, multi-view targets, generated mesh, and deformation eligibility, while repeated or symmetric components can share a single generated mesh across instances.
The root serves as the global reference frame, and each directed parent-to-child edge specifies both an attachment dependency (requiring the parent to be placed before its child) and one of three geometric relation types:
\texttt{slot} aligns designated mating interfaces via rigid contact-region alignment;
\texttt{fit} conforms a component onto an extended supporting surface, invoking penetration-guided ARAP deformation when rigid alignment leaves intersections on eligible parts; and
\texttt{hang} attaches a component at a localized support patch while preserving its gravity-aligned orientation from the global views.

\paragraph{Relation-aware modeling workflow.}
Given a reference image, the agent first generates the whole-object views $\mathcal{W}$ and parses the asset into component nodes and typed edges.
For each node, it selects either procedural scripting (for regular geometric structures) or native 3D synthesis driven by context-aware part views (Sec.~\ref{sec:multiview_planner}), executing independent branches in parallel according to tree dependencies.
Assembly then proceeds top-down from the root: for each child, the agent initializes scale and pose from the visual plan, invokes the geometric tools (Sec.~\ref{sec:assembly_tools}) dictated by its edge type, and inspects the rendered assembly to decide whether to accept the placement or iterate further.

\paragraph{Accelerating native 3D generation.}
For assets comprising dozens of components, running multi-step diffusion per part becomes costly.
We additionally employ Simplified Matching Distillation (SMD)~\cite{smd}, an on-policy velocity-regression framework, to distill a pretrained flow-matching teacher into a four-step student.
At inference time, the student performs four Euler steps with a single conditional model evaluation per step, eliminating the additional unconditional pass required by classifier-free guidance.

These designs enable agentic systems to imagine and generate individual components, and assemble them into a 3D model in a stable and semantically coherent way.

\section{Experiments}
\label{sec:experiments}

\begin{figure*}[t]
  \centering
  \includegraphics[width=\textwidth,height=0.88\textheight,keepaspectratio]{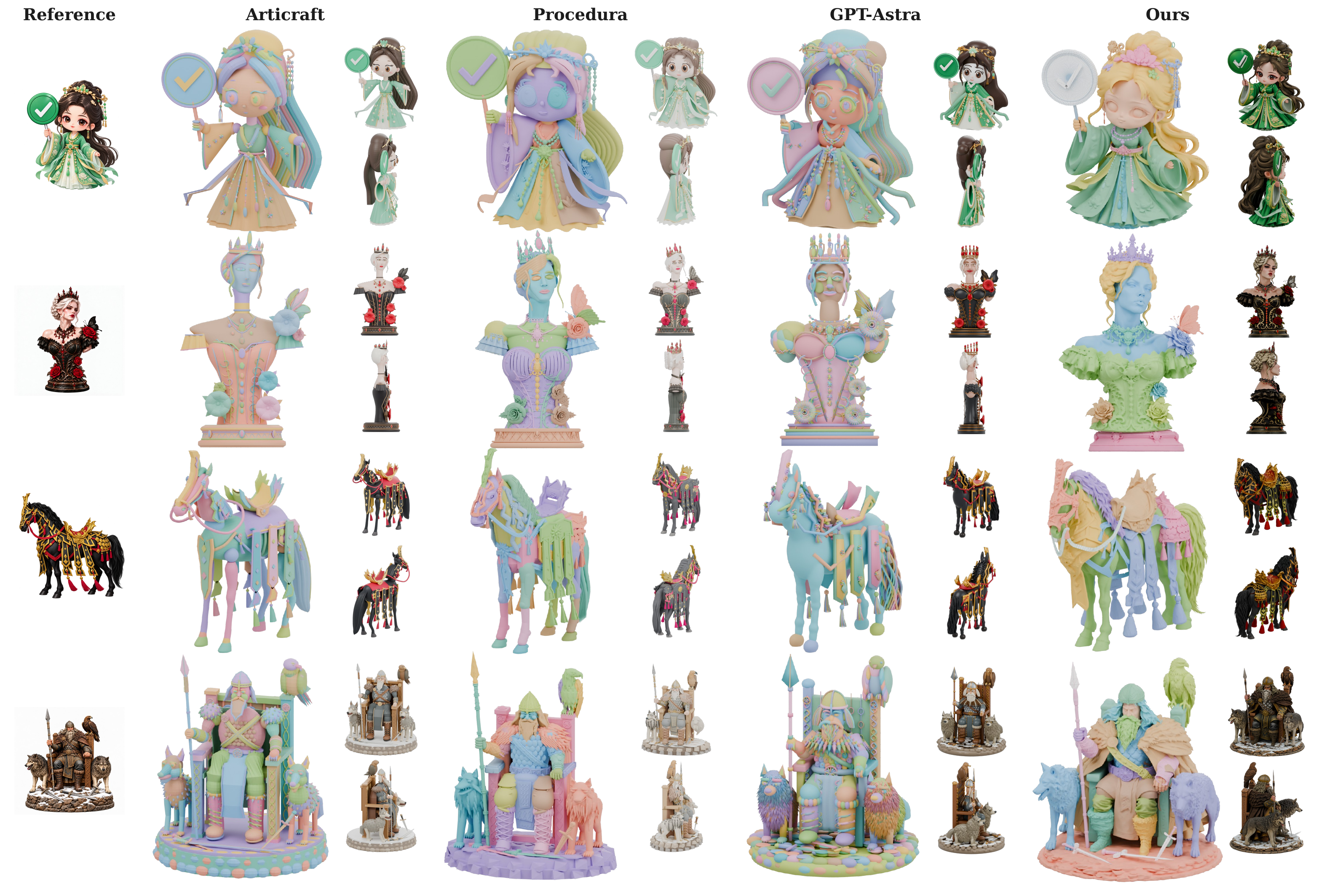}
  \caption{Qualitative comparison with agentic 3D modeling methods. Colors distinguish individual parts. Our procedural components use white faces with part-colored wireframes.}
  \label{fig:qualitative_comparison}
\end{figure*}

We evaluate \method on overall asset quality against existing agentic 3D modeling pipelines, compare against recent part-based 3D generators, and ablate our planning and geometric assembly modules.
Tabs.~\ref{tab:overall_comparison} and~\ref{tab:part_generation_comparison} summarize the quantitative comparisons.

\subsection{Experimental Setup}
\label{sec:experimental_setup}

\paragraph{Benchmark and metrics.}
We curate a benchmark spanning diverse task categories and levels of complexity.
All metrics reported in this section are computed on this benchmark.
Following Procedura~\cite{lin2026procedura}, each generated asset is centered and uniformly scaled so that its longest bounding-box dimension has unit length.
We render each asset from four orthographic views using a shared, clay material.

We report text-to-render similarity (\textbf{CLIP-T}) and image-to-render similarity (\textbf{CLIP-I}), averaged over the four views, to assess semantic alignment with the text description and visual alignment with the reference image, respectively.
We also report \textbf{SigLIP-2-I} as a complementary measure of image-to-render similarity, using SigLIP~2 So400m/16 at $384\times384$ resolution~\cite{tschannen2025siglip}.

Following Procedura~\cite{lin2026procedura}, we additionally use a vision-language model judge (\textbf{VLM Judge}) to evaluate the four clay renders.
We report normalized scores for geometric quality (\textbf{Geo}), aesthetics (\textbf{Aes}), and semantic fidelity (\textbf{Sem}).
Detailed definitions are provided in the supplementary.

\subsection{Quantitative Comparison}
\label{sec:comparison}

We first compare \method against recent agentic 3D modeling systems---Procedura~\cite{lin2026procedura}, Articraft~\cite{zhou2026articraft}, PartBloom~\cite{partbloom2026}, and img2threejs~\cite{img2threejs2026}---all driven by GPT6-Astra (high), as well as standalone GPT6-Astra (high) generating procedural Blender scripts directly (\textbf{GPT-Astra}).
To assess robustness across reasoning backbones, we also evaluate \method with GPT6.1-Sol (high) (\textbf{Ours (Sol)}).
As shown in Tab.~\ref{tab:overall_comparison}, \textbf{Ours (Astra)} achieves the highest scores across most metrics, demonstrating its effectiveness.
\textbf{Ours (Sol)} achieves the highest semantic score and second best scores in other dimension, confirming that our hybrid pipeline generalizes well across different VLM planners.
By contrast, pure procedural baselines (GPT-Astra, img2threejs) struggle with ornate organic shapes, while PartBloom's proxy-guided voxel refinement degrades fine part detail.

We next compare against native part-level 3D generators.
covering compositional diffusion (PartCrafter~\cite{lin2025partcrafter}), dual volume packing (PartPacker~\cite{tang2025efficientpartlevel3dobject}), mask-guided generation (OmniPart~\cite{yang2025omnipartpartaware3dgeneration}), full-resolution part grids (FullPart~\cite{ding2026fullpart}), and variable-granularity generation (FlexPart~\cite{flexpart}).
For OmniPart, we extract 2D part masks using its default segmentation pipeline~\cite{kirillov2023segment}.
Because FullPart's end-to-end layout predictor is unreleased, we evaluate its layout-conditioned stage using 3D bounding boxes estimated by GPT6-Astra (high), and similarly supply GPT6-Astra (high) 2D bounding boxes for FlexPart.
As reported in Tab.~\ref{tab:part_generation_comparison}, \method outperforms all part-based generators across every metric despite taking only the single reference image $I$.
Because one-shot part generators synthesize all components jointly, they frequently exhibit missing ornaments, coarse proportions, or misaligned part boundaries on complex multi-part assets.

\subsection{Qualitative Comparison}
\label{sec:qualitative_comparison}

Fig.~\ref{fig:qualitative_comparison} compares \method against Articraft, Procedura, and standalone GPT-Astra under the shared rendering setup (additional examples appear in the supplement).
Whereas procedural baselines simplify intricate structures into coarse primitives or distort relative proportions, \method preserves fine free-form surface detail alongside clean procedural subcomponents (rendered in white with colored wireframes) in a coherent, part-structured assembly.

\begin{figure*}[t]
  \centering
  \includegraphics[width=\textwidth]{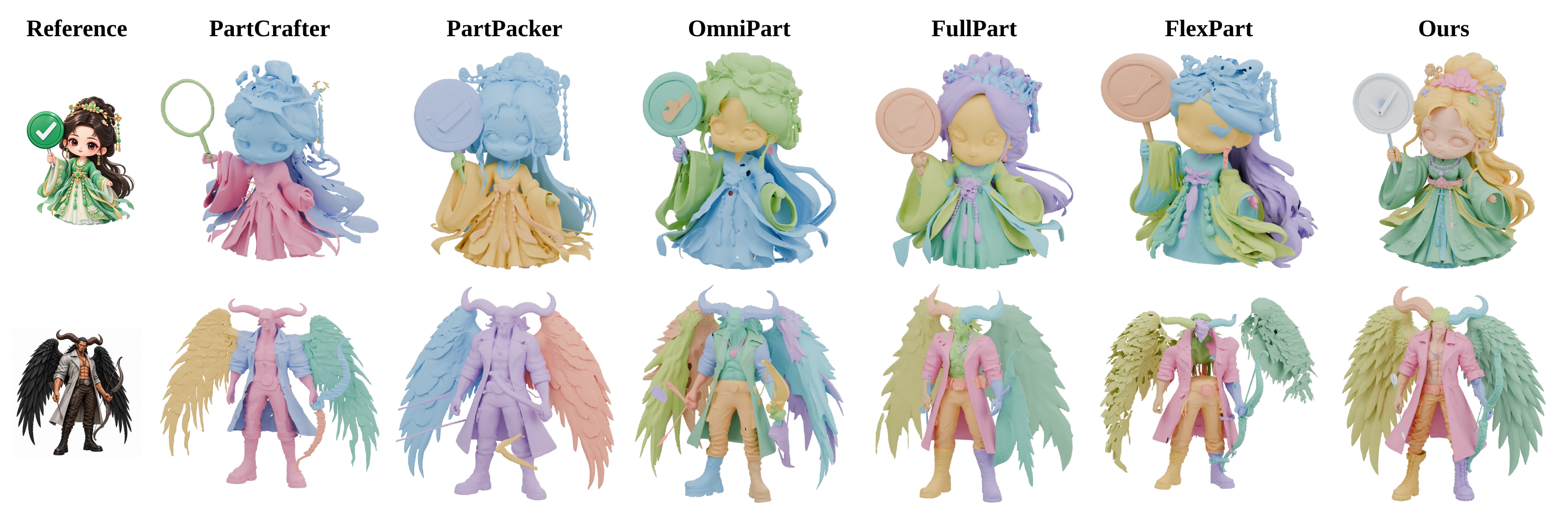}
  \caption{Qualitative comparison with part-based 3D generation methods. Each result retains its exported geometry and part representation. White faces with part-colored wireframes denote our procedural components.}
  \label{fig:part_generation_comparison}
\end{figure*}

Fig.~\ref{fig:part_generation_comparison} presents a comparison between our results and those from part-based 3D generative models. Our approach produces results with finer part segmentations, while also yielding individual parts of higher quality and greater detail.

\begin{table}[t]
  \centering
  \footnotesize
  \setlength{\tabcolsep}{2pt}
  \renewcommand{\arraystretch}{1.15}
  \resizebox{\columnwidth}{!}{%
  \begin{tabular}{@{}lcccccc@{}}
    \toprule
    & \multicolumn{3}{c}{Semantic Metrics} & \multicolumn{3}{c}{VLM Judge} \\
    \cmidrule(lr){2-4} \cmidrule(lr){5-7}
    Method & CLIP-T$\uparrow$ & CLIP-I$\uparrow$ & SigLIP-2-I$\uparrow$
    & Geo$\uparrow$ & Aes$\uparrow$ & Sem$\uparrow$ \\
    \midrule
    Procedura~\cite{lin2026procedura} & 71.15 & 184.64 & 0.7798 & 0.770 & 0.733 & 0.837 \\
    Articraft~\cite{zhou2026articraft} & 72.40 & 185.24 & 0.7671 & 0.652 & 0.548 & 0.822 \\
    PartBloom~\cite{partbloom2026} & 68.53 & 181.10 & 0.7392 & 0.467 & 0.496 & 0.756 \\
    GPT-Astra$^{\dagger}$ & 69.83 & 182.69 & 0.7513 & 0.652 & 0.593 & 0.815 \\
    Img2threejs~\cite{img2threejs2026} & 65.75 & 175.36 & 0.7012 & 0.541 & 0.400 & 0.681 \\
    \midrule
    Ours (Astra) & \textbf{72.96} & \textbf{190.35} & \textbf{0.7932} & \textbf{0.822} & \textbf{0.815} & \underline{0.844} \\
    Ours (Sol) & \underline{72.92} & \underline{189.60} & \underline{0.7901} & \underline{0.785} & \underline{0.793} & \textbf{0.859} \\
    \bottomrule
  \end{tabular}
  }
  \caption{Quantitative comparison. Bold and underlined values indicate the best and second-best results, respectively.
All agent-based methods use GPT6-Astra (high) as their reasoning model, except Ours (Sol), which uses GPT6.1-Sol (high).}
  \label{tab:overall_comparison}
\end{table}

\begin{table}[t]
  \centering
  \footnotesize
  \setlength{\tabcolsep}{1.5pt}
  \renewcommand{\arraystretch}{1.15}
  \resizebox{\columnwidth}{!}{%
  \begin{tabular}{@{}llcccccc@{}}
    \toprule
    & & \multicolumn{3}{c}{Semantic Metrics} & \multicolumn{3}{c}{VLM Judge} \\
    \cmidrule(lr){3-5} \cmidrule(lr){6-8}
    Method & Input & CLIP-T$\uparrow$ & CLIP-I$\uparrow$ & SigLIP-2-I$\uparrow$
    & Geo$\uparrow$ & Aes$\uparrow$ & Sem$\uparrow$ \\
    \midrule
    PartCrafter~\cite{lin2025partcrafter} & $I+N$ & 69.14 & 181.95 & 0.7219 & 0.333 & 0.415 & 0.689 \\
    PartPacker~\cite{tang2025efficientpartlevel3dobject} & $I$ & \underline{70.47} & \underline{185.67} & 0.7531 & \underline{0.600} & \underline{0.519} & \underline{0.748} \\
    OmniPart~\cite{yang2025omnipartpartaware3dgeneration} & $I+M$ & 68.06 & 181.03 & \underline{0.7604} & 0.489 & 0.496 & \underline{0.748} \\
    FullPart$^{\dagger}$~\cite{ding2026fullpart} & $I+B_3$ & 70.03 & 184.47 & 0.7600 & 0.496 & 0.489 & 0.726 \\
    FlexPart$^{\dagger}$~\cite{flexpart} & $I+G$ & 69.16 & 180.76 & 0.7304 & 0.378 & 0.415 & 0.704 \\
    \midrule
    Ours & $I$ & \textbf{72.96} & \textbf{190.35} & \textbf{0.7932} & \textbf{0.822} & \textbf{0.815} & \textbf{0.844} \\
    \bottomrule
  \end{tabular}
  }
  \caption{Part-based generation comparison on the benchmark. Input lists the released interfaces: $I$, reference image; $N$, requested part count; $M$, 2D part masks; $B_3$, 3D part boxes; $G$, 2D point, box, or mask prompts. $^{\dagger}$: We annotate 3D part boxes and 2D boxes for FullPart~\cite{ding2026fullpart} and FlexPart~\cite{flexpart} with GPT6-Astra.}
  \label{tab:part_generation_comparison}
\end{table}

\subsection{Ablation Study}
\label{sec:ablation}

We ablate our three core design choices on the same benchmark using GPT6.1-Sol (high) as the reasoning model (Tab.~\ref{tab:ablation}).
First, replacing our hierarchical multi-view planner with a \textit{Single-view planner} (regenerating each native part from its front view while retaining contact alignment and ARAP) causes a sharp drop in Geo, Aes, and CLIP-T, confirming that single-view part conditioning leaves back and side geometry ambiguous and incompatible across parts.
Second, disabling contact-region grounding (\textit{w/o contact region}) reduces Geo to $0.674$:  generative image and 3D synthesis are stochastic, relying solely on image-inferred poses often leaves parts floating or misaligned.
Finally, removing ARAP refinement (\textit{w/o ARAP}) also degrades most of the metrics; notably, \textit{w/o ARAP} attains a slightly higher Sem score because leaving parts undeformed avoids subtle silhouette shifts at the cost of unresolved local interpenetrations.

\begin{table}[t]
  \centering
  \footnotesize
  \setlength{\tabcolsep}{2pt}
  \renewcommand{\arraystretch}{1.15}
  \resizebox{\columnwidth}{!}{%
  \begin{tabular}{@{}lcccccc@{}}
    \toprule
    & \multicolumn{3}{c}{Semantic Metrics} & \multicolumn{3}{c}{VLM Judge} \\
    \cmidrule(lr){2-4} \cmidrule(lr){5-7}
    Variant & CLIP-T$\uparrow$ & CLIP-I$\uparrow$ & SigLIP-2-I$\uparrow$
    & Geo$\uparrow$ & Aes$\uparrow$ & Sem$\uparrow$ \\
    \midrule
    Full method & \textbf{72.92} & \textbf{189.60} & \textbf{0.7901} & \textbf{0.785} & \textbf{0.793} & 0.859 \\
    Single-view planner & 70.55 & 187.18 & 0.7754 & 0.681 & 0.719 & 0.859 \\
    w/o contact region & 71.24 & 188.59 & 0.7864 & 0.674 & 0.733 & 0.844 \\
    w/o ARAP & 71.82 & 189.28 & 0.7828 & 0.770 & 0.785 & \textbf{0.867} \\
    \bottomrule
  \end{tabular}
  }
  \caption{Ablation study of our core design choices.
All variants use GPT6.1-Sol (high) as the reasoning model.
The \textit{w/o contact region} and \textit{w/o ARAP} variants disable corresponding stage respectively, while keeping all other stages enabled.}
  \label{tab:ablation}
\end{table}

\section{Applications}
\label{sec:applications}
\begin{figure}[t]
  \centering
  \includegraphics[width=\columnwidth]{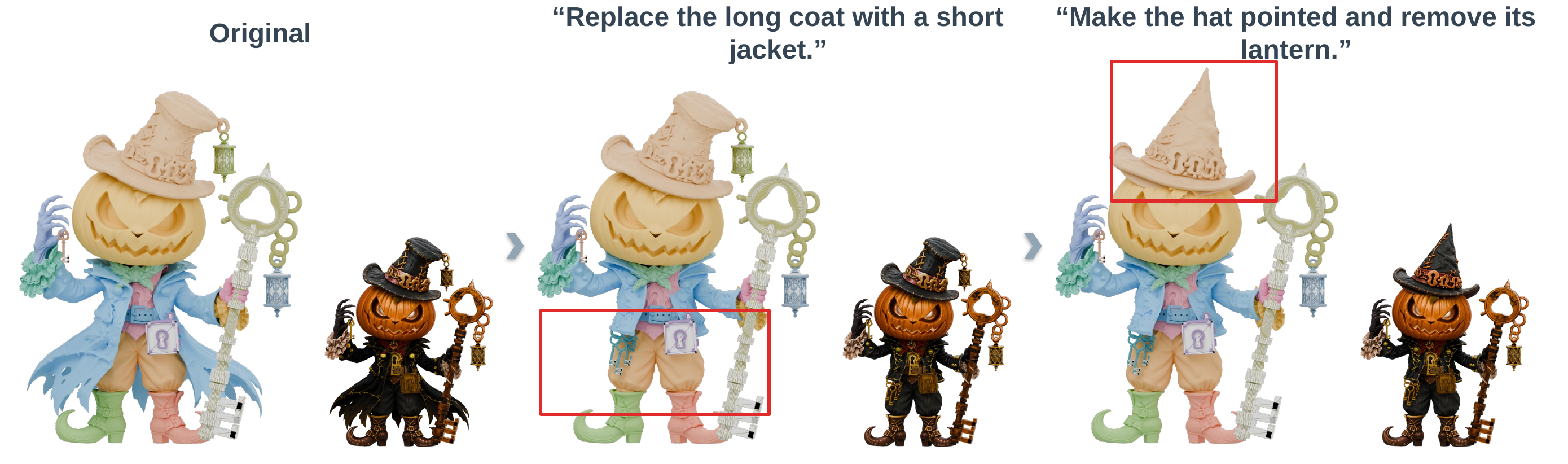}
  \caption{Part-level editing of a pumpkin character. We performed two consecutive edits, each using a single sentence as input.  }
  \label{fig:part_editing}
\end{figure}

\paragraph{Part-level editing.}
The explicit part structure of \method enables straightforward editing of a modeled object through a natural-language edit instruction.
Given this input, the VLM first invokes an image generation model to edit the target part's four-view images, then regenerates its mesh from the edited views.
The updated mesh is reassembled into the object, and the relative placements of its child parts are adjusted to accommodate the new geometry.
Fig.~\ref{fig:part_editing} shows the original pumpkin character and two successive edits.
The second edit retains the short jacket from the first, illustrating how the part structure supports incremental revisions.

\section{Conclusion}
\label{sec:conclusion}

We presented \method, a hybrid agentic framework that integrates multi-view visual planning, agent-accessible geometric tools, and relation-aware orchestration for complex 3D modeling.
By combining procedural scripting and native 3D synthesis with contact-region alignment and penetration-guided ARAP deformation, \method constructs detailed, part-structured assemblies with consistent proportions and clean inter-part contacts.

Despite the aforementioned progress, several limitations remain.
VLM-based contact annotation can occasionally misidentify mating patches on thin or cluttered parts.
While ARAP effectively resolves localized clipping, extensive interpenetration can leave the agent unable to determine appropriate deformation constraints, leading to incorrect repairs.
Exploring tighter feedback between geometric collision checks and distilled local synthesis remains a promising avenue for faster and more reliable agentic 3D creation.

\FloatBarrier

{
  \small
  \bibliographystyle{ieeenat_fullname}
  \bibliography{main}
}
\clearpage
\CraftSupplementFloats
\makeatletter
\begin{bibunit}[ieeenat_fullname]
\def\@extra@b@citeb{supp}
\def\@extra@binfo{supp}
\maketitlesupplementary
\raggedbottom
\setlength{\textfloatsep}{10pt}
\setlength{\floatsep}{8pt}
\setlength{\intextsep}{8pt}

\section{Implementation Details}
\label{sec:supp_implementation}
\paragraph{Multi-view conditioned 3D generation training and distillation.}
We use Step1X-3D~\cite{li2025step1x} as our native 3D backbone and fine-tune it with four-view image conditioning. 
The model conditions on front, right, back, and left RGB images.
We encode canonical view indices using sinusoidal embeddings, inject them into DINOv2~\cite{oquab2023dinov2} features through learned gated affine modulation, and concatenate the resulting view tokens as cross-attention conditions for the shape denoiser.
Our dataset contains approximately 650k 3D assets.
Multi-view training runs for 27,000 steps on 32 GPUs, with a per-GPU batch size of 4.
We use Muon as the optimizer with a learning rate of $10^{-5}$ and $\epsilon=10^{-6}$. Gradients are clipped to a norm of 1.
We optimize a mean-squared-error flow-matching objective with logit-normal timestep sampling (mean 0, standard deviation 1).

We subsequently apply Simplified Matching Distillation (SMD)~\cite{smd} to obtain a four-step student.
Distillation runs for 6,000 iterations on 32 GPUs, using a per-GPU batch size of 8 without gradient accumulation.
We use AdamW with a learning rate of $10^{-5}$, $\beta_1=0.9$, $\beta_2=0.999$, $\epsilon=10^{-8}$, and no weight decay.
We use a teacher classifier-free guidance scale of 5 and four randomly sampled pivot query points per trajectory segment, with the teacher-repulsion term disabled.
At inference, the student uses four Euler steps without unconditional model evaluation.

\paragraph{Image generation model.}
Both global four-view image generation and context-aware part-view generation use OpenAI's built-in image-generation tool, documented as GPT Image~2 (\texttt{gpt-image-2})~\cite{openai2026builtinimagegeneration}.
The global stage conditions on the original image and its saved description; the part stage conditions on the complete global views together with detailed part descriptions.
Before generation, we ask vision-language models to describe each part's shape and relationships with neighboring parts in detail, and feed these descriptions to the image-generation model as additional conditioning.
Both Astra- and Sol-based agents invoke this same image-generation interface.

\paragraph{Benchmark.}
We collect 16 representative examples spanning human characters, animals, furniture, architecture, and other object categories as our benchmark.
This benchmark includes objects with diverse geometric properties, including regular shapes, organic forms with intricate surface detail, and many structurally complex assemblies combining heterogeneous components.
We will release our benchmark as well as the evaluation tools.

\paragraph{Evaluation metrics.}

We report three metrics to evaluate the semantic consistency of our methods. Text-render (CLIP-T) and reference-image-render (CLIP-I) alignment use a frozen ViT-B/32 model and L2-normalized embeddings. CLIP-T averages the four render--text cosine similarities using a GPT-generated description of each reference image. CLIP-I averages the four render--reference cosine similarities against the original reference image. Both scores use the $100\times2.5$ reporting scale inspired by caption CLIPScore~\cite{hessel2021clipscore}. 
SigLIP-2-I uses the frozen SigLIP~2 So400m/16 model at $384\times384$ resolution~\cite{tschannen2025siglip}.
For object $i$, the score is $\frac{1}{4}\sum_{v=1}^{4}\hat{f}(R_{i,v})^\top\hat{f}(I_i)$, where $\hat{f}$ is the L2-normalized image embedding.

For perceptual evaluation, we follow Procedura~\cite{lin2026procedura} in using vision-language models to assess geometric quality, aesthetics, and semantic fidelity.
During evaluation, a visual judge scores each four-view set and its fixed reference-derived description jointly on three 1--10 axes, normalized as $\operatorname{clip}((s-1)/9,0,1)$.
We instruct the judge to assess each axis independently.
\textbf{Geo} focuses on geometric completeness, well-formed surfaces, plausible proportions and attachments, and the absence of visible unintended intersections or floating components.
\textbf{Aes} focuses on the visual quality and clarity of the object's shape and details.
\textbf{Sem} focuses on fidelity to the reference-derived description, including major structures, inter-part relationships, pose, and identifying details.

\section{Runtime Analysis}
\label{sec:supp_runtime}
\begingroup
\setlength{\intextsep}{6pt}

In the recorded timing comparison, \method operates on a similar time scale to Articraft and PartBloom, with substantially lower recorded costs than Procedura, while achieving stronger geometric quality, aesthetics, and image alignment in the main-paper evaluation.
We measure runtime using a single H100 GPU for geometry and texture generation.

\paragraph{Stage costs.}

Fig.~\ref{fig:supp_runtime_breakdown} further breaks down the recorded costs of Ours (Astra) into global planning, part-view synthesis, native/procedural mesh generation, and contact-based assembly.
Assembly dominates recorded work because of the cost of contact-region processing and iterative mesh deformation.
Generation is the second most time-consuming stage, with geometry generation, texture generation, and post-processing performed sequentially for each part.

\begin{figure}[H]
  \centering
  \includegraphics[width=0.94\columnwidth]{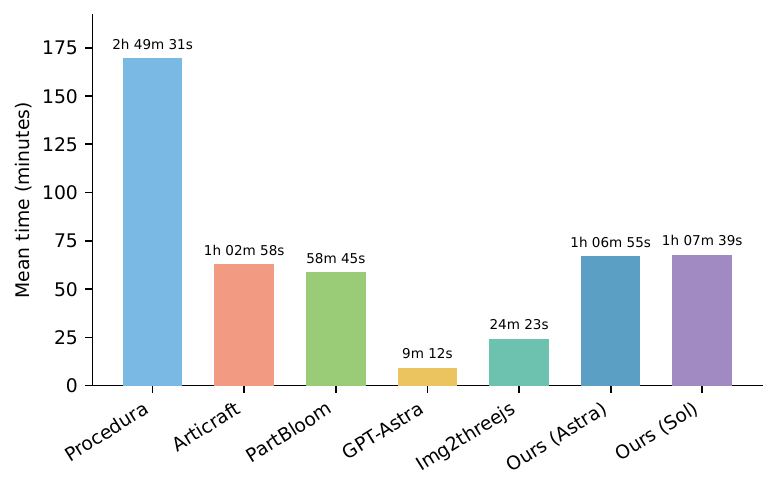}
  \caption{Mean recorded runtime for Procedura~\cite{lin2026procedura}, Articraft~\cite{zhou2026articraft}, PartBloom~\cite{partbloom2026}, GPT-Astra, Img2threejs~\cite{img2threejs2026}, and our method.}
  \label{fig:supp_runtime_comparison}
\end{figure}

\begin{figure}[H]
  \centering
  \includegraphics[width=0.86\columnwidth,trim=0 25bp 0 25bp,clip]{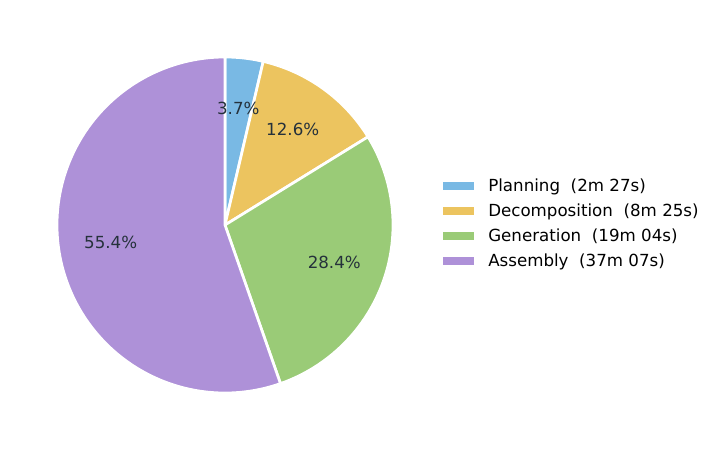}
  \caption{Mean recorded time per stage for Ours (Astra).}
  \label{fig:supp_runtime_breakdown}
\end{figure}

\endgroup

\setlength{\dbltextfloatsep}{8pt}
\setlength{\dblfloatsep}{8pt}
\renewcommand{\topfraction}{0.95}
\renewcommand{\dbltopfraction}{0.95}
\renewcommand{\textfraction}{0.05}
\renewcommand{\floatpagefraction}{0.8}
\renewcommand{\dblfloatpagefraction}{0.8}
\setlength{\@fptop}{0pt}
\setlength{\@fpsep}{8pt}
\setlength{\@fpbot}{0pt plus 1fil}
\setlength{\@dblfptop}{0pt}
\setlength{\@dblfpsep}{8pt}
\setlength{\@dblfpbot}{0pt plus 1fil}
\section{Additional Results}
\label{sec:supp_qualitative}

\begin{figure*}[!b]
  \centering
  \includegraphics[width=0.92\textwidth]{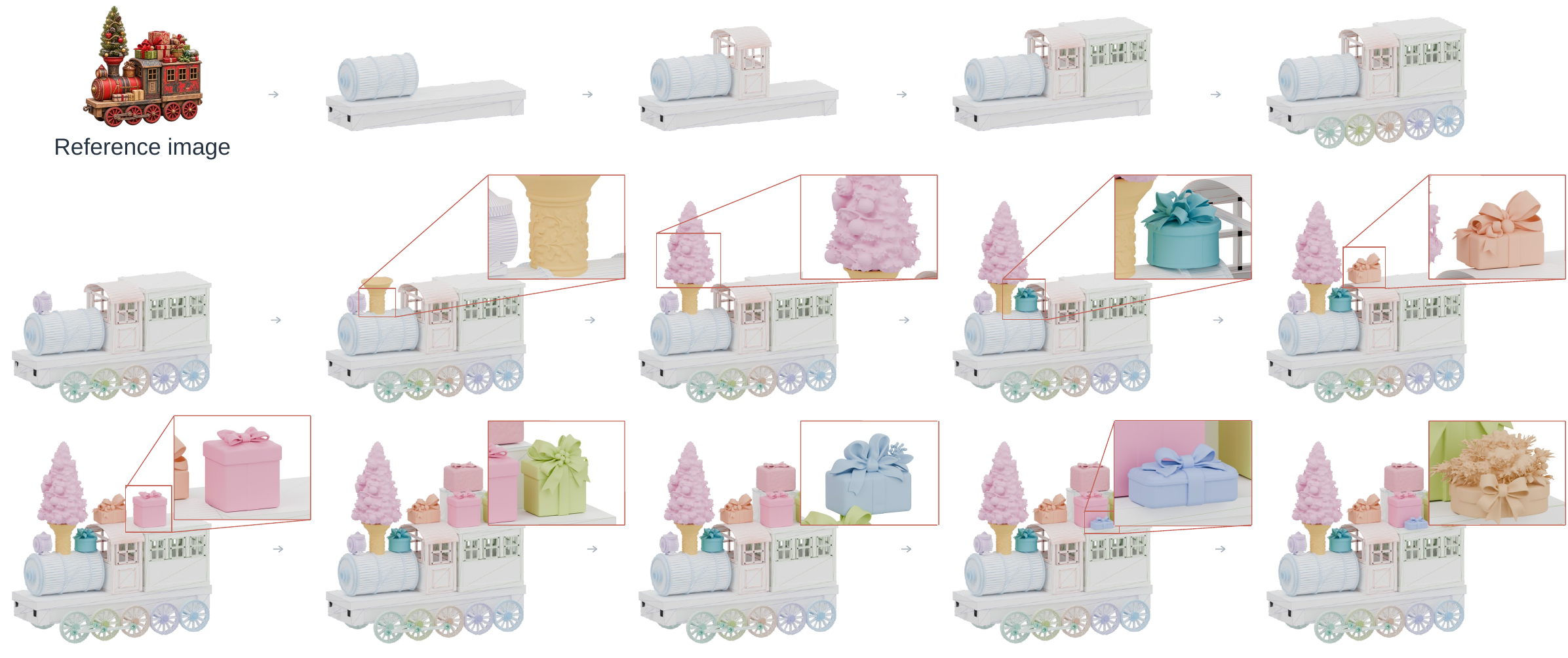}
  \caption{Reference image followed by selected stages of locomotive assembly. Procedural components use colored wireframes, while neural components use solid part colors.}
  \label{fig:supp_train_assembly}
\end{figure*}

\paragraph{Additional visualization.}

Fig.~\ref{fig:supp_train_assembly} illustrates selected stages of locomotive assembly, with magnified views of component geometry after placement.
Fig.~\ref{fig:astra_gallery} presents additional modeling results from our benchmark, produced by our Astra-driven pipeline. The system employs procedural modeling for regular, angular components, while delegating complex freeform surfaces to native 3D generation models.

\begin{figure*}[!t]
  \input{figures/astra_gallery_figure}
\end{figure*}

\paragraph{More visual comparisons.}
\begin{figure}[!t]
  \input{figures/supp_comparison_assembly_harness_figure}
\end{figure}
To evaluate our assembly harness, we ask Astra to assemble the same generated part meshes directly and compare the result with our Astra-driven harness in Fig.~\ref{fig:supp_assembly_harness}.
Both settings receive identical input information: the parsed \texttt{graph.json}, the four whole-object reference views, and each part's mesh and rendered views.
By enforcing part relationships and providing our dedicated geometry tools, our harness coordinates densely contacting components, avoiding the visible inter-part penetrations (such as those between the belt and the coat) or gaps at connections (at the right hand) seen in the direct assembly.
Together, these constraints produce a more coherent assembly in the crowded waist region highlighted in the figure.

Fig.~\ref{fig:supplementary_comparison} presents additional selected examples, complementing the examples in the main paper. Our method consistently outperforms the compared methods, producing smoother mesh surfaces and more semantically meaningful components.
Fig.~\ref{fig:part_based_comparison_1} compares more examples with part-level generation methods~\cite{lin2025partcrafter,tang2025efficientpartlevel3dobject,yang2025omnipartpartaware3dgeneration,ding2026fullpart,flexpart}. Our method generates geometry with finer-grained part decompositions while avoiding inter-part intersections.

\begin{figure*}[!tp]
  \centering
  \input{figures/supplementary_comparison_figure}
  \par\smallskip
  \input{figures/supplementray_part_based_comparison_figure}
\end{figure*}

\section{More Applications}
\begin{figure*}[!t]
  \centering
  \includegraphics[width=0.85\textwidth]{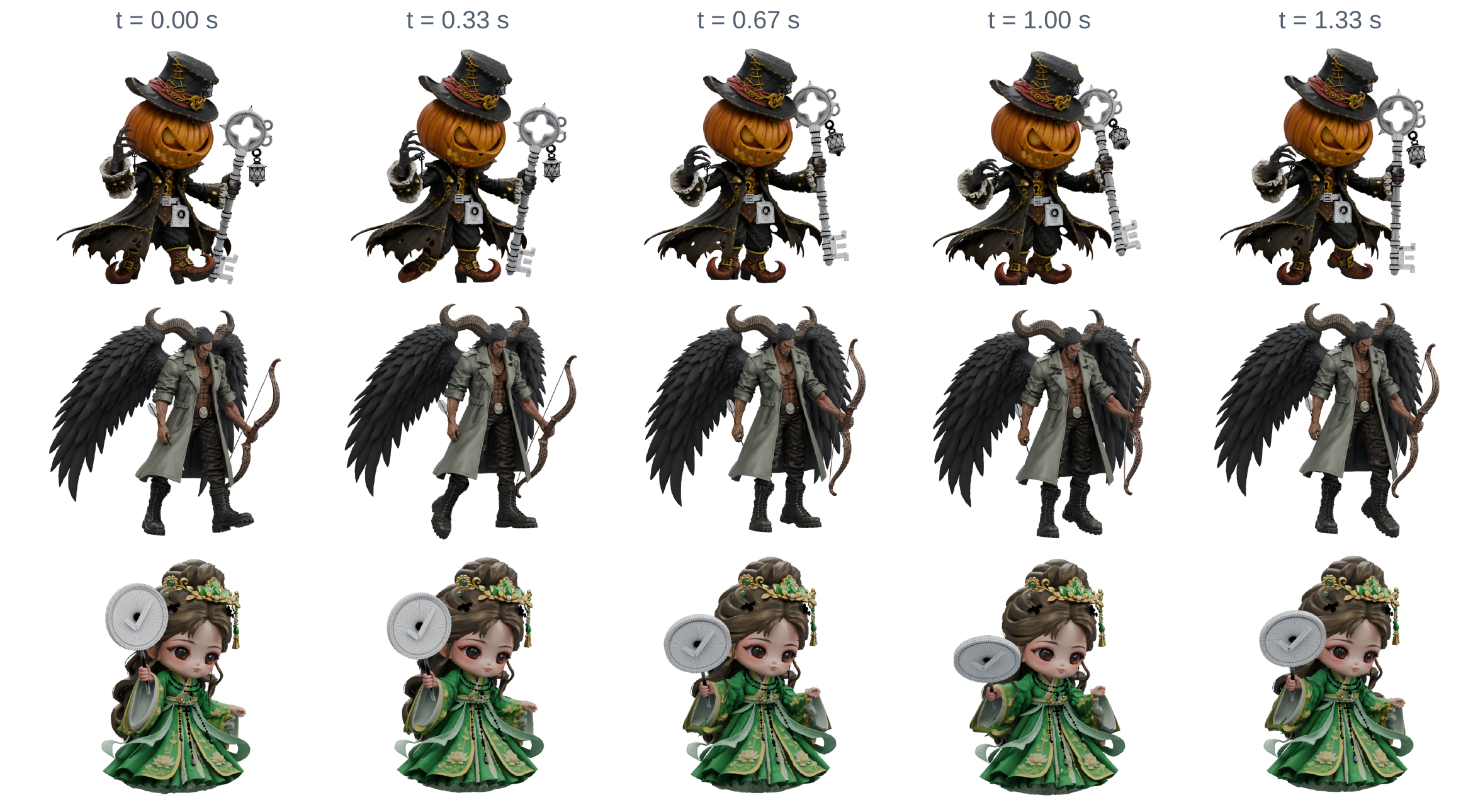}
  \caption{Part-aware rigging using UniRig~\cite{zhang2025unirig} with graph-constrained skinning weights. Each row shows one character at successive times in the same Human Walk animation~\cite{mesh2motion2026walk}.}
  \label{fig:supp_rigging}
\end{figure*}

\paragraph{Part-aware rigging.}
We use UniRig~\cite{zhang2025unirig} to predict a skeleton and initial skinning weights on a simplified inference copy with 50,000 faces, then transfer the weights to the original high-resolution meshes while retaining their part identities.
For each example, we specify an explicit part-to-bone mapping using the part descriptions, mesh geometry, and predicted joint location.
The nodes and direct attachment edges in \texttt{graph.json} constrain the permitted influences: deformable parts retain their assigned bones, and cross-part blending is allowed only for explicitly selected, directly connected neighbors within a local rest-pose contact region.
Rigid parts, such as the pumpkin head and staff, receive unit weight on a single driver bone.
Finally, we retarget Mesh2Motion's public Human Walk animation~\cite{mesh2motion2026walk} to each skeleton.
Fig.~\ref{fig:supp_rigging} shows matched phases of the same walking animation.

\section{Detailed Harness Workflow}
\label{sec:supp_harness}
\begin{algorithm}[tbp]
\caption{Multiview hybrid modeling and assembly}
\label{alg:supp_harness}
\footnotesize
\textbf{Input:} Reference image $I$.\quad
\textbf{Output:} Textured assembly and component graph $G$.
\par\smallskip
\begin{tabular}{@{}r@{\enspace}p{0.89\columnwidth}@{}}
 & \textbf{A. Whole-object planning} \\
1 & Observe $I$ and generate four whole-object reference views. \\
2 & Parse $G$: parts, parent--child relations, neighbor contacts, shared groups, and deformation permissions. \\
3 & Check missing parts and establish assembly precedence. \\
 & \textbf{B--C. Component generation} \\
4 & \textbf{For each} canonical part in $G$: \\
5 & \quad Route regular parts to procedural modeling using reference crops. \\
6 & \quad Route other parts to native 3D generation using generated four-view part images. \\
7 & \quad Validate the mesh, cache actual mesh renders, and generate textures. \\
8 & Reuse canonical assets for shared instances. \\
 & \textbf{D. Sequential assembly} \\
9 & \textbf{For each} part in assembly order: \\
10 & \quad Initialize pose and scale using references and mesh renders. \\
11 & \quad For \texttt{fit}, inspect mounting orientation and refine placement. \\
12 & \quad For \texttt{slot}/\texttt{hang}, annotate paired contact regions, back-project, and place the part. \\
13 & \quad Render all views; inspect contacts and placement. \\
14 & \quad If penetration is confirmed and deformation is permitted within budget: \\
15 & \qquad Annotate fixed/moving controls and multiview pixel offsets; validate constraints and solve local ARAP. \\
16 & \qquad Render the candidate and recheck contacts. \\
17 & \quad Explicitly retain or reject the candidate; commit the selected mesh. \\
18 & Render and export the completed assembly. \\
\end{tabular}
\end{algorithm}

Algorithm~\ref{alg:supp_harness} details the design our our harness, from a single reference to the exported assembly.

\paragraph{Reference planning and component structure parsing (A).}
Observations of the original image describe appearance, pose, attachments, and occlusions, providing conditioning for front, back, left, and right whole-object reference views.
The agent constructs a typed assembly graph whose nodes represent components and whose edges comprise parent--child assembly edges and additional neighbor edges.
The parent--child edges form a rooted assembly tree: each non-root component has one assembly parent, and its tree edge encodes an attachment dependency and a typed \texttt{fit}/\texttt{slot}/\texttt{hang} relation.
Neighbor edges supplement the tree by recording contact relationships with components other than the assembly parent.
Thus, the tree defines the assembly hierarchy, while the tree edges and neighbor edges together form the full graph of inter-part relationships.
The graph also records semantic/structural part boundaries, shared groups, and explicit deformation permissions.
Assembly respects parent-before-child, canonical-before-instance, and inner-before-covering precedence.
A second pass checks for missing parts and recognizes repetitive patterns.

\paragraph{Component view generation (B).}
Each part is annotated with detailed and directional descriptions, including decorations and neighboring parts to exclude, to condition generation together with the complete reference views.
Parts generated using the native 3D generation model require four views of the complete part as conditioning inputs.
For procedural modeling, we use a crop of the part from the complete view.
Image-generation sessions run concurrently.

\paragraph{Hybrid geometry and texture generation (B--C).}
Regular canonical parts use unscaled cropped images and Python mesh programs, while irregular canonical parts use the native 3D generation route.
The default gate checks mesh integrity and caches renders.
Instances reuse, mirror, or repeat canonical geometry and textures, preserving material and UV provenance, while undergoing independent placement and connection checks.

\paragraph{Relation-specific placement (D).}
We render four views each time a new component is assembled.
During assembly, reference images and mesh renderings guide direct translation, rotation, and uniform scaling, with additional source-axis proportion adjustments for the root.
We use different assembly procedures for different relations.
For \texttt{fit}, the agent first inspects the parent's local mounting orientation, then iterates pose and canonical-axis proportions within an adjustment budget.
For \texttt{slot}/\texttt{hang}, paired surfaces are annotated as contact regions; back-projected overlays are inspected within two preflight drafts.
Every candidate requires inspection and an explicit retain/reject decision from the agent.

\paragraph{Penetration review and local deformation (D).}
\begin{figure}[!t]
  \centering
  \includegraphics[width=\columnwidth]{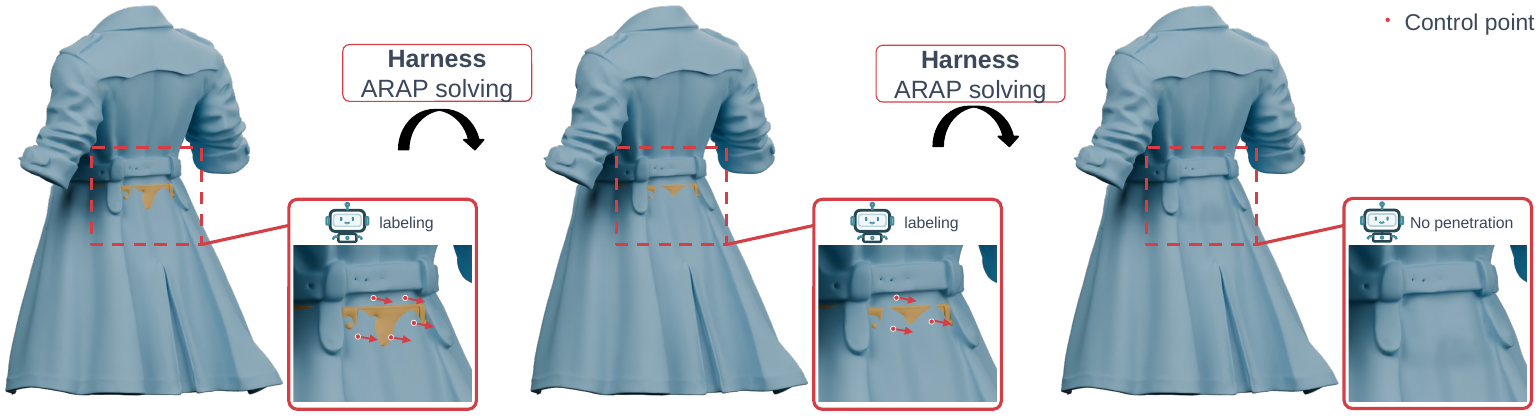}
  \caption{Agent-guided ARAP deformation. In each step, the agent judges if there is any visible penetration, and labels control points and movement directions (red dots and arrows) for ARAP solving.}
  \label{fig:supp_arap_coat}
\end{figure}

Every explicitly deformable part undergoes an independent penetration review.
Review uses part-colored scenes with real occlusion, reference crops, and isolated surfaces. The agent identifies regions penetrated by neighboring parts located inside or behind the current part.
Confirmed issues are resolved using ARAP, which requires additional control-point annotations and pixel offsets.
The system validates evidence, coverage, and constraints, triangulates targets, and executes deformation.
Candidates require inspection before acceptance.
This process is further demonstrated by
Fig.~\ref{fig:supp_arap_coat}.

\FloatBarrier
{\footnotesize\putbib[main]}
\end{bibunit}
\makeatother

\end{document}